\documentclass{article}
\usepackage{pifont}
\usepackage[dblblindworkshop, final]{neurips_2026}

\workshoptitle{ML4Molecules: Agentic Systems for Molecular Sciences}

\usepackage[utf8]{inputenc} 
\usepackage[T1]{fontenc}    
\usepackage{url}            
\usepackage{booktabs}       
\usepackage{amsfonts}       
\usepackage{amsmath}
\usepackage{nicefrac}       
\usepackage[expansion=false]{microtype} 
\usepackage{graphicx}
\usepackage{float}

\usepackage{xcolor}         
\usepackage{hyperref}       

\setcitestyle{round}

\title{HyProt: A Long-Context Hybrid Attention-SSM Protein Language Model and a Matched Comparison with Transformers}

\author{
  Lina Bellahmidi \\
  InstaDeep \\
  Paris, France 
  \And
  Ghassene Jebali\thanks{Corresponding authors: \texttt{g.jebali@instadeep.com}, \texttt{o.bent@instadeep.com}} \\
  InstaDeep \\
  Paris, France \\
  \And
  Arturo Fiorellini-Bernardis \\
  InstaDeep \\
  Paris, France
  \And
  Sebastien Boyer \\
  InstaDeep \\
  Paris, France
  \And
  Oliver Bent\footnotemark[1]\\
  InstaDeep \\
  Paris, France
}

\begin{document}

\maketitle

\begin{abstract}
Protein language models sit at one of two extremes in how they handle sequence context. Transformers such as ESM-2 attend to every pair of residues, which is precise but costs compute that grows with the square of the sequence length. State-space models such as LC-PLM instead compress the whole sequence into a fixed-size memory, which keeps the cost linear in length but gives up exact recall of distant positions. Hybrid attention-SSM models occupy a useful middle ground for text and DNA. We investigate this hybrid design in the protein setting, focusing on its accuracy–efficiency trade-off. In this paper we introduce HyProt, an 8M-parameter hybrid attention-SSM protein language model pretrained on UniRef50 with a masked language modeling objective. We compare it against a transformer trained with the same data, optimizer, and token budget, so that any difference comes from the architecture. HyProt performs on par with the matched transformer on ProteinGym. Held-out UniRef50 perplexity diverges at roughly 4K residues: below this threshold, the transformer is slightly ahead, while HyProt avoids the sharp degradation the transformer suffers above it. The throughput crossover falls around 8K residues, where the quadratic cost of attention becomes the bottleneck. These results position the hybrid backbone as a practical middle point on the precision-efficiency spectrum for protein modeling. This is work in progress. We are scaling to larger models and adapting the training for downstream tasks such as protein-protein interactions.
\end{abstract}

\section{Introduction}

Protein language models are widely used to represent protein sequences for tasks such as variant effect prediction, structure prediction, and interaction modeling. Most of them are transformers \citep{transformer} trained with a masked language modeling objective \citep{bert,esm1b,prottrans,esm2}. Self-attention compares every residue to every other residue, which is what lets contact maps and even atomic-level structure emerge from masked language modeling alone \citep{esm2}. The price is a cost that grows quadratically with protein sequence length. This shows up directly in how these models are trained: ESM-2 crops proteins to 1024 tokens, and although its rotary position embeddings \citep{rope} allow extrapolation in principle, behavior past the training window is largely untested.

Length is not equally important everywhere. Most single proteins are short, so the quadratic cost is not the limiting factor for them. It bites in the long tail of multi-domain proteins, and also systematically whenever several chains are modeled together, as in protein complexes and protein-protein interactions (PPIs). The Multimeric INteraction Transformer (MINT) of \citet{mint} applies self-attention within each chain and adds separate cross-chain attention blocks, between chains, in addition to the approach of ESM-2, partly to avoid treating a long concatenation of chains as one sequence.

\paragraph{Hybrid models in language and DNA.}
Outside biology, the usual answer to the quadratic cost is not to replace attention but to mix it with something cheaper. Jamba \citep{jamba}, Samba \citep{samba}, Zamba \citep{zamba}, and Hymba \citep{hymba} combine attention layers with Mamba-style state-space layers \citep{mamba}. The argument is that the two are complementary: attention gives precise recall within a bounded window, while the recurrent state carries compressed information over any distance at constant cost per token. Hymba also adds learnable meta tokens that are prepended to the input and act as a small global memory \citep{hymba}. The same recipe has been applied to genomics by HybriDNA, a hybrid Transformer-Mamba2 model for long DNA sequences \citep{hybridna}.

\paragraph{Long-context protein models.}
For proteins, applications of long-context models have focused on pure state-space model (SSM) approaches. ProtMamba is trained on long concatenations of homologous sequences, using per-sequence delimiter tokens and per-sequence position indices \citep{protmamba}. PTM-Mamba uses bidirectional gated Mamba blocks for post-translational modification prediction \citep{ptmmamba}. Closest to the work presented here, LC-PLM pretrains a bidirectional Mamba on UniRef50 with an MLM objective, and reports better scaling, better length extrapolation, and gains over ESM-2, which  are greatest for long proteins and complexes \citep{lcplm}. PRIMA follows the same bidirectional Mamba recipe but adds a two-phase schedule,  retraining on single sequences before continuing on concatenated interacting pairs \citep{prima}. Together this work shows the SSM end is viable for proteins. The middle of the spectrum has not been tested.

\paragraph{HyProt.}
In this work we take the middle path. If pure attention and pure SSM are the two endpoints, and hybrids sit in a useful middle for text and DNA, the open question for proteins is what that middle costs and what it buys. In HyProt, the two mechanisms run side by side in the same block rather than one after the other. The attention branch uses a fixed window, so it always looks at nearby residues, while the Mamba branch reads the whole sequence and carries the global context. Each block therefore sees local detail and long-range context at the same time. Only the last layer uses global attention, so the cost of the model stays well below that of a transformer as sequences get longer. We pretrain HyProt on UniRef50 with an MLM objective, compare it to a Protein Encoding Transformer (PET) trained under the same protocol at matched scale, and evaluate both on ProteinGym \citep{proteingym}. Our contributions are enumerated as follows:

\begin{enumerate}
\item \textbf{A hybrid attention-SSM protein language model.} Existing protein SSM models are pure-SSM; existing hybrid Mamba-transformers target text and DNA. We test that middle point for proteins and describe the choices the protein setting needs.
\item \textbf{A measurement of the mixed-memory trade-off.} We report how accuracy, compute, and memory change with protein sequence length against a matched transformer, and where on the length distribution the hybrid's gain appears.
\item \textbf{Efficiency at scale.} We give throughput and peak-memory curves against context length, and show where the hybrid becomes faster than a transformer of the same size.
\end{enumerate}

\section{Methods}

\subsection{Dataset}
    
    We pretrain both models on UniRef50 \citep{uniref}, the UniProt Reference Clusters at 50\% identity, which keeps only one representative sequence per cluster and spans all domains of life. The corpus is therefore large and diverse while staying non-redundant, so the model cannot simply memorize near-identical sequences.

    We use release 2026\_01. We keep sequences of every length and do not filter short proteins. Sequences longer than 1024 amino acids are cropped to a random window of 1024 tokens, following \citet{esm2}. We hold out 250,000 clusters for testing and train/validate on the rest. Sequences are tokenized with the ESM-2 alphabet \citep{esm2}. Batches are built with a token budget instead of a fixed number of sequences, and sequences of similar length are grouped together so that padding stays small. The same data, splits, cropping, and batching are used for both models.

\subsection{Architecture}

HyProt follows the hybrid-head design of Hymba \citep{hymba}. Each block takes one input and passes it to two branches at the same time: an attention branch and a Mamba-2 branch \citep{mamba2}. The attention branch uses a sliding window of 512 tokens, so a residue only attends to its neighbors, and the cost of this branch grows linearly with protein length. The Mamba branch is bidirectional and reads the whole sequence both ways, carrying long-range context in a fixed-size state. The two outputs are combined and passed through a feed-forward layer. Only the last layer uses global attention, but thanks to flash attention \citep{flashattention}, the memory footprint stays linear in length at every layer, and with a single global layer the compute stays below a transformer's as we scale in length.

Meta tokens are a fixed set of trained embeddings that every residue token can read. In Hymba they are reported to act as a learned cache initialization and to absorb attention that would otherwise be drawn to uninformative positions \citep{hymba}. We keep them for the same reason. Appendix~\ref{sec:ablation} measures their effect on perplexity and downstream fitness prediction. We do not verify the attention-sink mechanism itself in the protein setting and leave that to future work.

HyProt has 6 layers, a hidden size of 256, and 8 attention heads. We prepend 32 learnable meta tokens to every input, they are shared across all proteins and are read by both branches in every block \citep{hymba}. The attention branch uses rotary position embeddings \citep{rope}; the Mamba branch needs no positional encoding because its recurrence already depends on order. In total the model has 7.62M parameters.

As a baseline, we train a PET with the ESM-2 architecture \citep{esm2} and the same parameter count, using 6 layers, a hidden size of 320 and 20 attention heads. The baseline uses full self-attention and rotary position embeddings.

\subsection{Training}

Both models are trained with the masked language modeling objective \citep{bert}. We select 15\% of the tokens in each sequence; of these, 80\% are replaced by a mask token, 10\% by a random amino acid, and 10\% are left unchanged. The loss is the cross-entropy between the predicted and the true token at the selected positions.

We use AdamW \citep{adam, adamw} with $\beta_1 = 0.9$, $\beta_2 = 0.999$, $\epsilon = 10^{-8}$, and a weight decay of 0.01. The learning rate is warmed up over the first 5000 steps to a peak of $6 \times 10^{-4}$ and then decayed with a cosine schedule to one tenth of the peak. Gradients are clipped at a norm of 1.0. We train for 800k steps with a batch of 524k tokens, which corresponds to 420B tokens in total. We use BOS and EOS tokens to signal the beginning and end of proteins. Training was run on 2 H100 GPUs and took 5.8 days for HyProt and 3.5 days for PET. HyProt is therefore about 1.7 times slower to train at this context length. This is expected: the crops are short enough that the quadratic term of attention is small, while the recurrent scan of the Mamba branch adds a fixed cost per token. The throughput advantage reported in Section~\ref{sec:efficiency} appears only once sequences get long. The two models share the same objective, optimizer, schedule, token budget, and hardware.

\section{Results}

\subsection{ProteinGym}
We evaluate HyProt and PET with zero-shot prediction on ProteinGym \citep{proteingym}, a large scale benchmark of deep mutational scanning (DMS) assays that measure experimentally the fitness of protein variants relative to a wild type sequence. We use the v1.3 substitution benchmark with 217 DMS assays spanning 2.5M single and multi-point mutants, they are grouped by biological property under five functional categories: activity, binding, expression, organismal fitness, and stability. We adapted the scoring pipeline from the official ProteinGym ESM baseline \citep{proteingym} where each mutant is scored from the model's masked marginal likelihood zero-shot, and we report the Spearman correlation between predicted and measured fitness, averaged within each category. SE is the non-parametric bootstrap Standard Error over $10{,}000$ assay resamples and applies to the Overall column only; differences smaller than it are within sampling noise.

UniRef50 contains the wild type sequences of most ProteinGym assays. This is standard for zero-shot evaluation, since the experimental measurements are never seen during training, and both models are trained on the same data, so the comparison between them is unaffected.

\begin{table}[H]
  \caption{Zero-shot ProteinGym Spearman $\rho$ by functional category.}
  \label{tab:proteingym}
  \centering
  \begin{tabular}{lccccccc}
    \toprule
    Model & Overall & SE & Binding & Expression & Stability & Activity & Org.\ Fitness \\
          & (217)   &    & ($n{=}13$) & ($n{=}18$) & ($n{=}66$) & ($n{=}43$) & ($n{=}77$) \\
    \midrule
    HyProt   & 0.2554 & ± 0.014 & 0.2707 & 0.2790 & 0.3231 & 0.2419 & 0.1545 \\
    PET   & 0.2553 & ± 0.014 &0.2582 & 0.2846 & 0.3233 & 0.2439 & 0.1566 \\
    \bottomrule
  \end{tabular}
\end{table}

HyProt matches PET's fitness prediction at equal parameter budget; the headline metric is a tie. The largest margin is in the binding category, though with only 13 assays this is preliminary. It is still an encouraging signal for downstream binding tasks such as protein-protein interaction. PET recovers marginal leads on the rest of the categories, but Organismal fitness seems to be the hardest category for both models.

\subsection{Long-context performance}

\subsubsection{Zero-shot perplexity stratification}
\begin{figure}[H]
  \centering
  \includegraphics[width=0.9\linewidth]{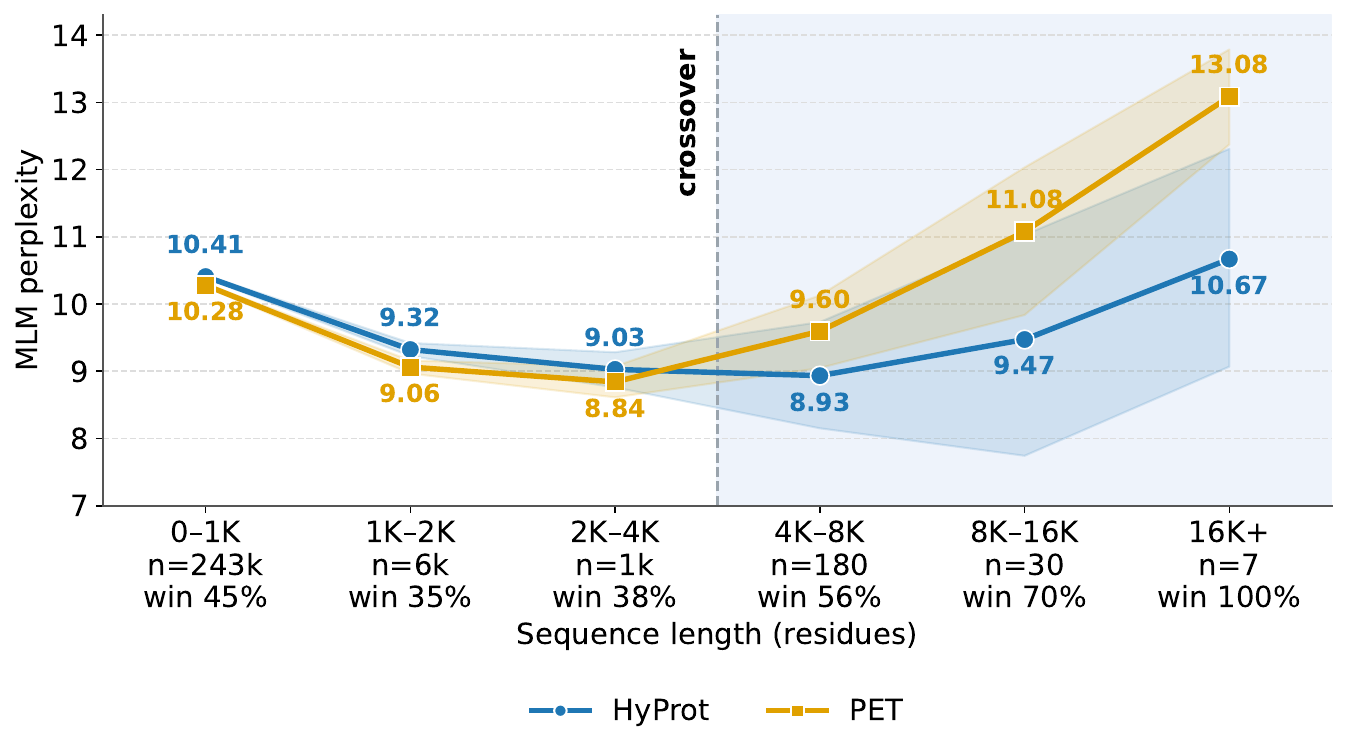}
  \caption{Zero-shot MLM perplexity on test set by sequence length intervals, with 95\% confidence interval. Lower is better.}
  \label{fig:ppl_length}
\end{figure}

After training, we measure how well each model fits held-out sequences as a function of length. We report token weighted masked language modeling perplexity on a held-out UniRef50 test split (250K sequences), masking 15\% of residues under identical masks for both models. Sequences are fed at full length up to 16{,}384 residues, well beyond the 1024 residue training context, and grouped into fixed length ranges (Figure~\ref{fig:ppl_length}); the longest bins hold few sequences, hence their wide confidence intervals.

PET is slightly better than HyProt up to $\sim$4K residues, where the curves cross. Both therefore extrapolate well to roughly four times their 1024-token training context. Beyond that PET degrades sharply while HyProt degrades far more gradually, which represents the language modeling counterpart to the throughput advantage that emerges with some length offset (Section~\ref{sec:efficiency}).

Figure \ref{fig:ppl_length} also reports the win rate, the fraction of sequences in each bin on which HyProt attains lower perplexity than PET. Because both models are scored under identical masks, this is a paired per-sequence comparison, so it is not limited by the small counts in the longest bins. The win rate crosses over at the same length as the perplexity means, with PET holding the majority below it and HyProt's win rate growing with length.

\subsubsection{Inference efficiency} \label{sec:efficiency}

\begin{figure}[H]
  \centering
  \begin{minipage}{0.48\linewidth}
    \centering\includegraphics[width=\linewidth]{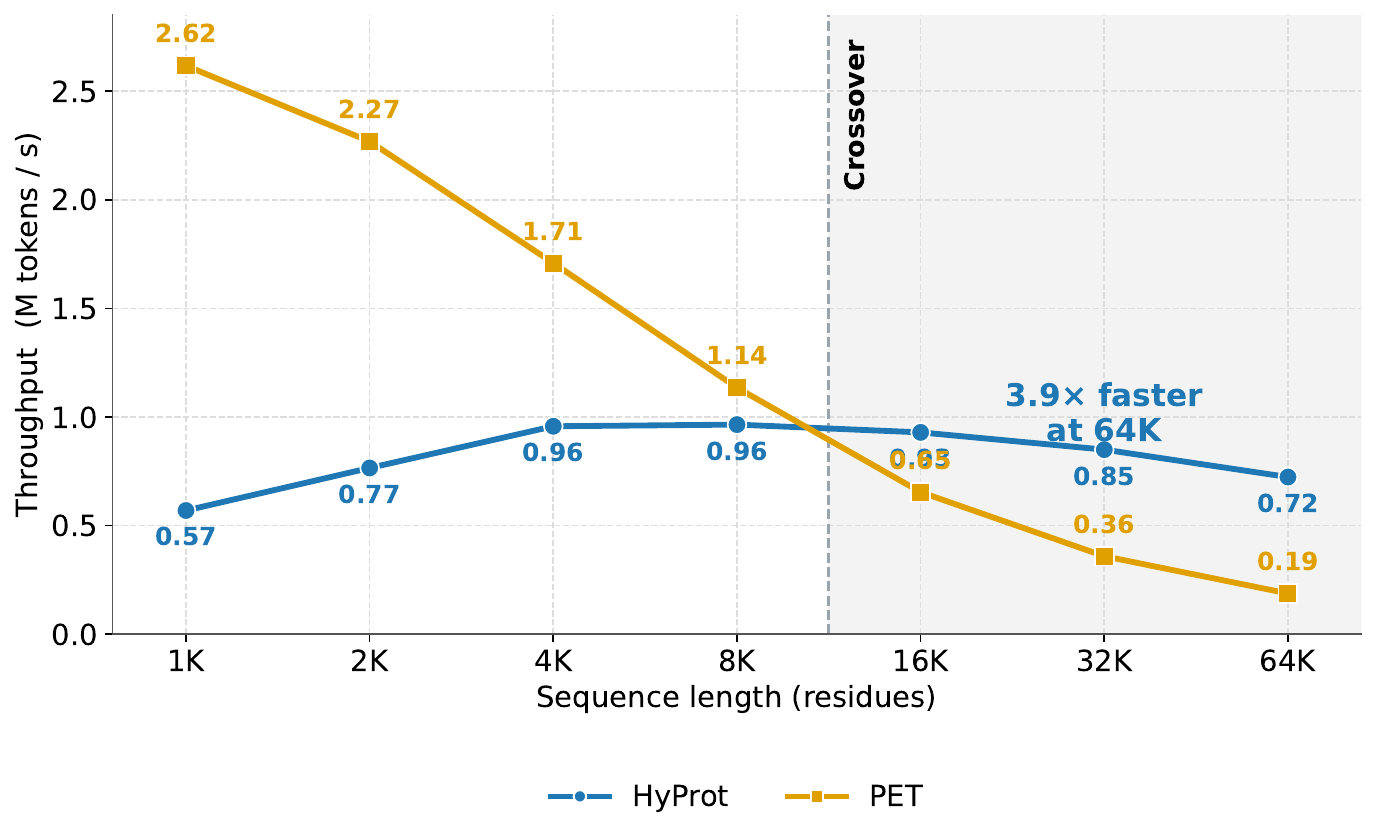}
  \end{minipage}\hfill
  \begin{minipage}{0.48\linewidth}
    \centering\includegraphics[width=\linewidth]{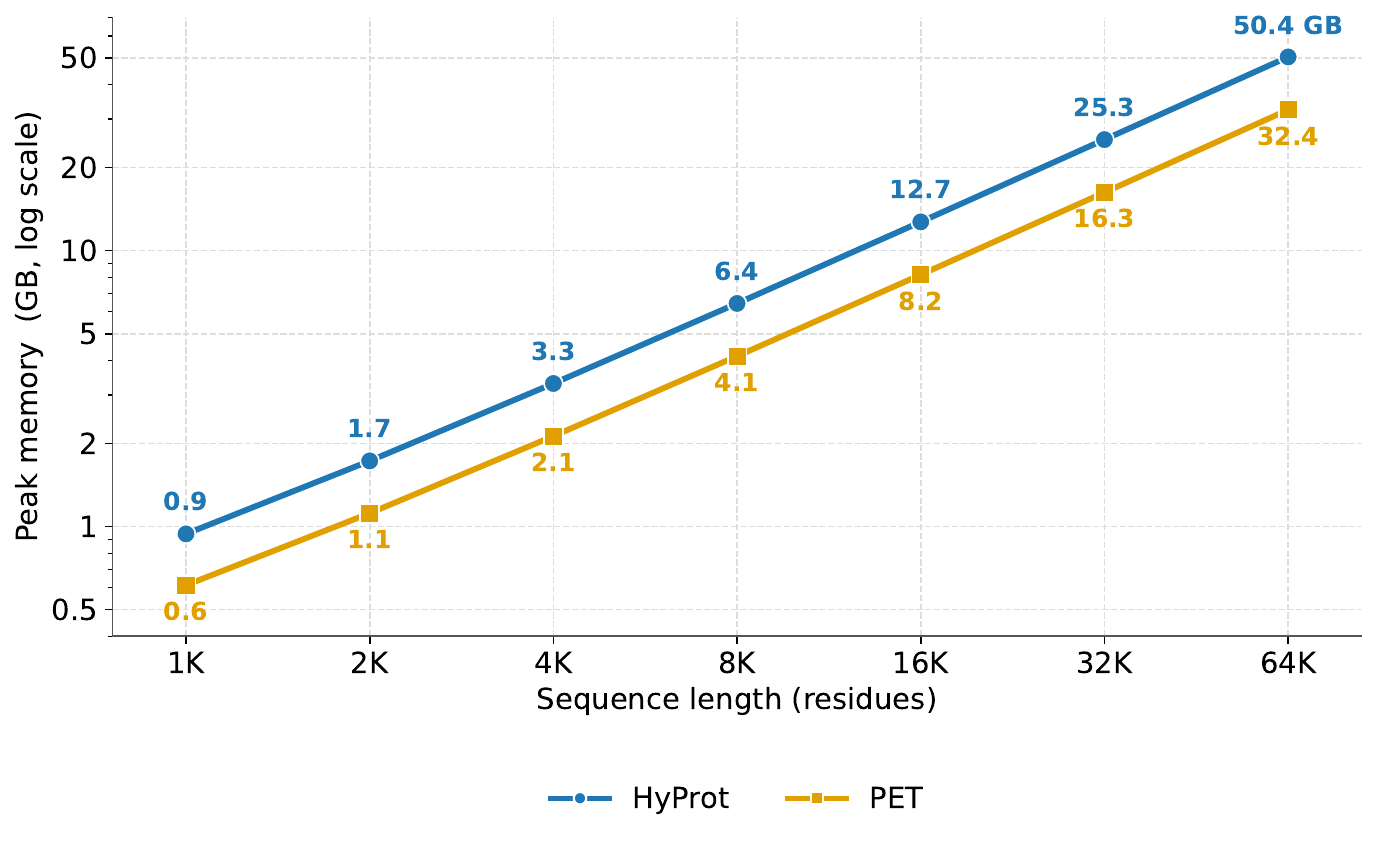}
  \end{minipage}
  \caption{Left: long-context inference throughput. Right: peak inference memory.}
  \label{fig:efficiency}
\end{figure}

We benchmark single forward inference on one H100-80GB across a context length sweep, batch 32, measuring throughput and peak memory (Figure~\ref{fig:efficiency}). At each length $L$, we feed a batch of $32$ sequences of exactly $L$ random residues with no padding.
 HyProt degrades gracefully when sequence length increases, whereas PET's $O(L^2)$ attention collapses. The curves cross slightly above 8K tokens, beyond which HyProt is strictly faster, reaching $3.9\times$ PET's throughput at 64K residues. Because PET uses flash attention, peak memory is linear in $L$ for both models. HyProt's is consistently about $1.5\times$ higher, since its two branches run in parallel rather than in sequence, every block pays for both the attention and the bidirectional scan.
The efficiency gain is therefore a compute/throughput win at a constant extra 50\% memory cost, rather than a memory win.

Single proteins rarely reach the crossover lengths, so the gain does not apply to them. It applies to the setting we are targeting next: complexes and multi-chain inputs, where several chains are joined into one long input and total length grows with the number of chains.

\section{Conclusion and Outlook}

We trained a parallel hybrid attention-SSM protein language model (HyProt) and compared it to a transformer (PET) trained the same way. At 8M parameters, the two are indistinguishable on ProteinGym overall within bootstrap error, with a non-significant lead on binding that motivates follow-up on interaction tasks. The difference appears with length: on held-out MLM perplexity, PET is slightly ahead up to 4K residues, beyond which it degrades sharply while HyProt degrades far more gradually. HyProt is also faster beyond $\sim$8K, reaching $3.9\times$ PET's throughput at 64K, at a constant extra 50\% memory cost. So past the area of 4K to 8K residues, HyProt shows both better MLM perplexity and higher inference throughput than the matched transformer.

The small model size may limit the ability to exploit additional pretraining data. The same effect is reported for ESM-2 at this scale \citep{esm2}. The next step is to train larger models and see how the gap between HyProt and PET evolves with scale. We also measure one endpoint of the spectrum only, so our results show that the hybrid improves on the attention end at long context, not that it improves on the SSM end. A matched pure bidirectional-Mamba baseline is needed for that and is the other comparison we plan to run.

We also plan to post-train HyProt for protein-protein interaction. Two or more chains are joined into one sequence with separator tokens, and the model reads the whole set of chains as a single input. This is the case where the length advantage matters most, because complexes are longer than single sequences.

\medskip

{
\small
\bibliographystyle{plainnat}
\bibliography{refs}
}

\newpage
\appendix
 
\section*{Appendix}
 
\section{Model details}

\begin{figure}[ht]
  \centering
  \includegraphics[width=\linewidth]{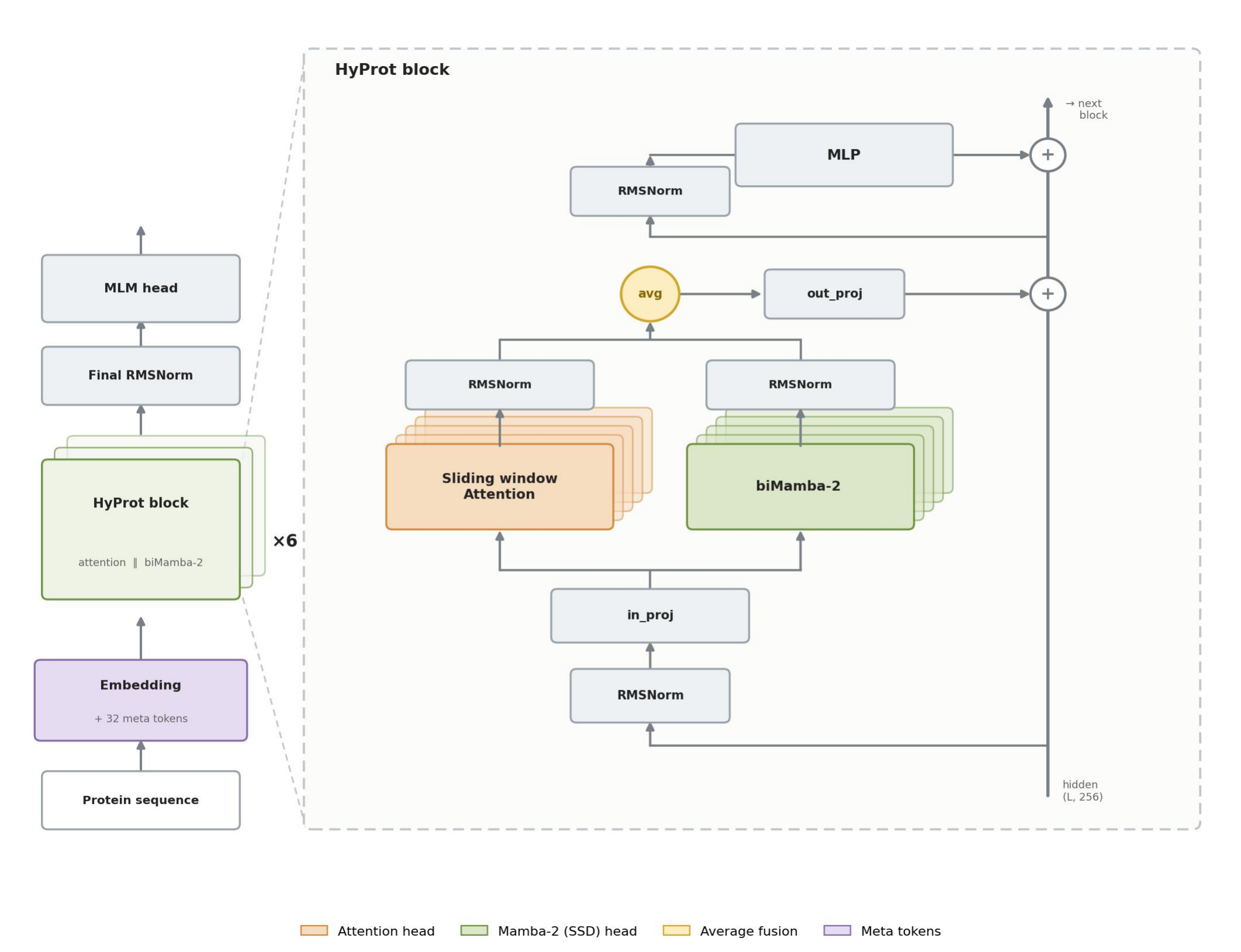}
  \caption{HyProt architecture.}
  \label{fig:architecture}
\end{figure}

\begin{table}[!ht]
  \caption{Model architecture metadata.}
  \label{tab:model_meta}
  \centering
  \small
  \begin{tabular}{lcc}
    \toprule
     & \textbf{HyProt} & \textbf{PET} \\
    \midrule
    Mixer            & biMamba-2 (SSD) $\parallel$ attention & full attention \\
    Hidden dim  & 256 & 320 \\
    Layers           & 6 & 6 \\
    Parameters       & 7.62\,M & 7.51\,M \\
    \midrule
    \multicolumn{3}{l}{\emph{Attention}} \\
    \quad heads $\times$ dim   & $8\times64$ & $20\times16$ \\
    \quad KV heads (in layer)           & $1$ & $20$ \\
    \quad window               & $512$ (1 global) & all global \\
    \midrule
    \multicolumn{3}{l}{\emph{SSM (Mamba-2 / SSD)}} \\
    \quad $d_{\text{inner}}$ (expand) & 512 ($2\times$) & -- \\
    \quad heads $\times$ headdim       & $8\times64$ & -- \\
    \quad state size  & 128 & -- \\
    \quad conv kernel                  & 3 & -- \\
    \midrule
    FFN (act.)         & 384  & 1280  \\
    Meta tokens        & 32 & -- \\
    Positional enc.\   & RoPE & RoPE \\
    \bottomrule
  \end{tabular}
\end{table}

\section{Model Ablation} \label{sec:ablation}
We perform ablations on components of our model, focusing on the setting of language modeling. 

\subsection{Meta tokens}
We first start by disabling meta tokens to study their contribution for protein language modeling. We retrain the HyProt model from scratch with the exact same setting for the same amount of steps but without any meta token prepended, we then evaluate the ablated model on the same benchmarks as HyProt and PET (Table \ref{tab:ablation}). On
aggregate the two are a tie; accuracy, perplexity, and ProteinGym $\rho$ values are all within noise.

\begin{table}[H]
  \caption{Pretraining metrics on validation set; ProteinGym zero-shot Spearman}
  \label{tab:ablation}
  \centering \small \setlength{\tabcolsep}{4pt}
  \begin{tabular}{lcc cccccc}
    \toprule
    & \multicolumn{2}{c}{Pretraining} & \multicolumn{6}{c}{Zero-shot ProteinGym $\rho$} \\
    \cmidrule(lr){2-3} \cmidrule(lr){4-9}
    Meta tokens & Acc. & PPL & Overall & Binding & Expr. & Stab. & Activity & Org.\ fit. \\
                &      &     & (217)    & (13)    & (18)  & (66)  & (43)     & (77)      \\
    \midrule
    \ding{51} & 0.2940 & 9.997 & 0.2554 & 0.2707 & 0.2790 & 0.3231 & 0.2419 & 0.1545 \\
    \ding{55} & 0.2936 & 9.980 & 0.2537 & 0.2615 & 0.2817 & 0.3206 & 0.2421 & 0.1549 \\
    \bottomrule
  \end{tabular}
\end{table}

\begin{figure}[H]
  \centering
  \includegraphics[width=0.7\linewidth]{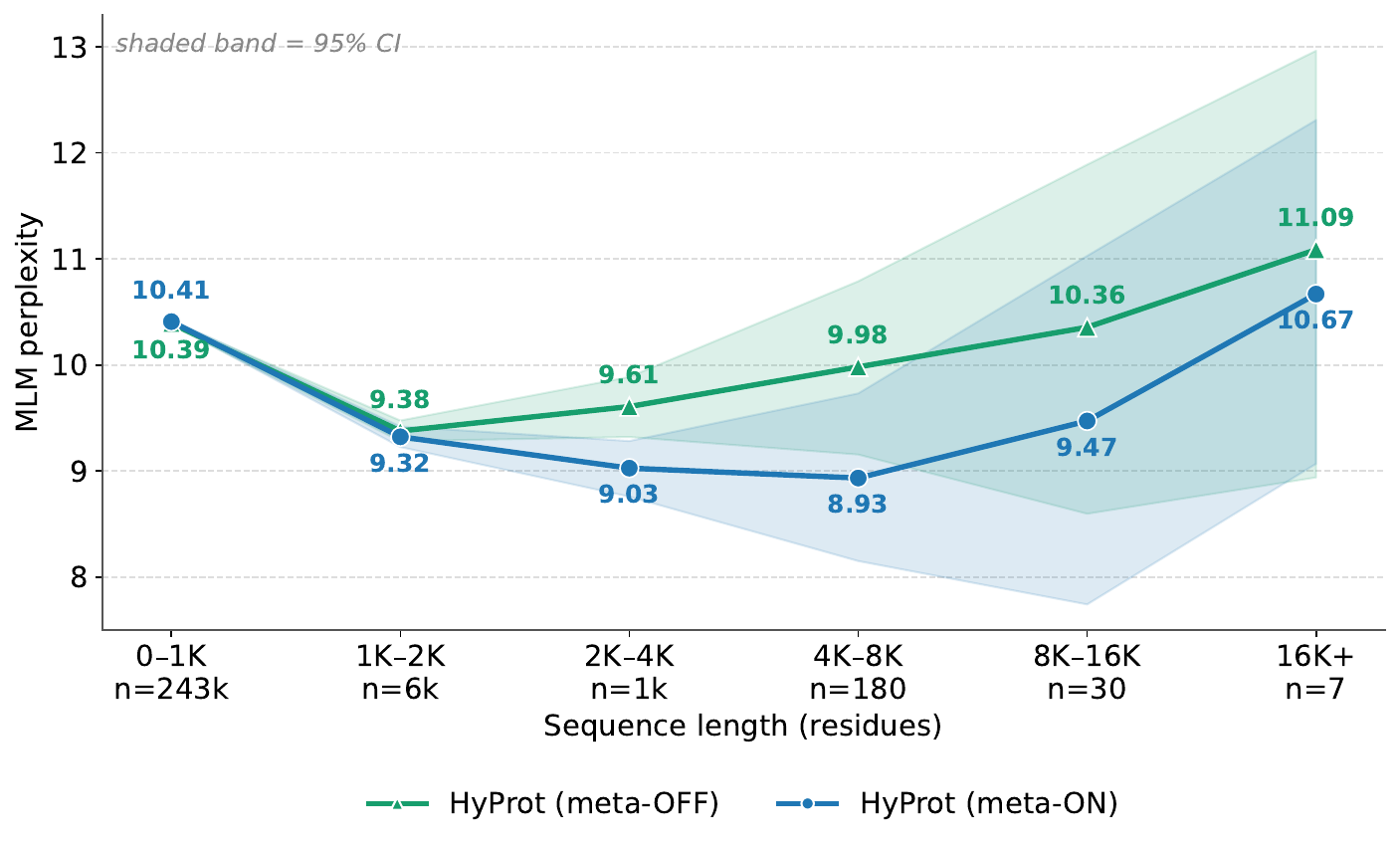}
  \caption{Comparison of MLM perplexity between HyProt and its ablation on test set by sequence length bin.}
  \label{fig:ppl_metaoff}
\end{figure}

However, the effect is length-dependent: stratified by sequence length, the meta tokens have little impact on short sequences but lower perplexity on long inputs ($\geq 2$k residues; Fig.~\ref{fig:ppl_metaoff}), hence the negligible aggregate effect on ProteinGym.

\subsection{Branch Contribution}
We next quantify each branch's contribution following \citet{hymba}, by knocking out an entire branch at once (all its heads) rather than one head at a time, recording the marginal rise in MLM perplexity on the held-out set, stratified by sequence length.

\begin{figure}[H]
  \centering
  \includegraphics[width=0.7\linewidth]{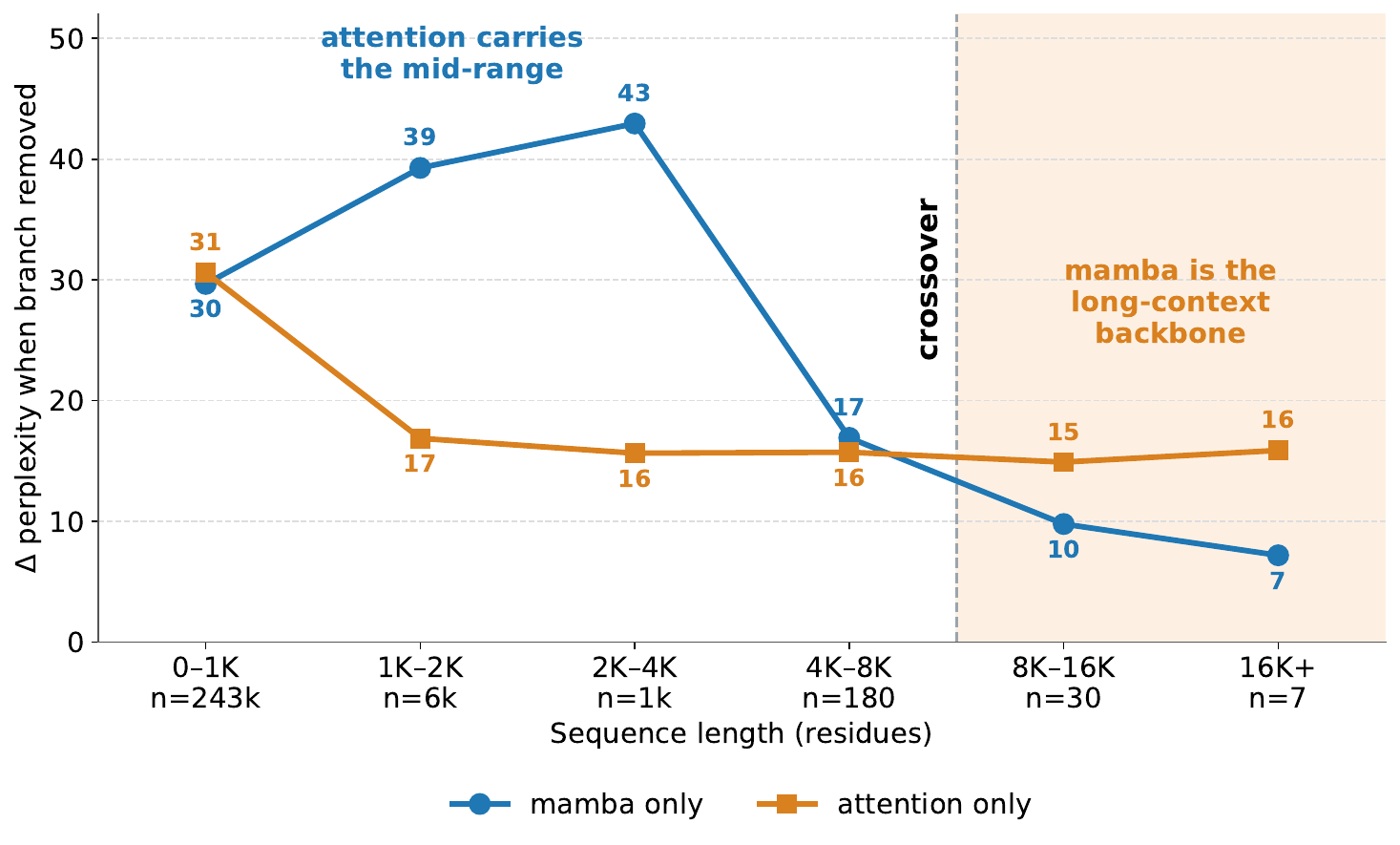}
  \caption{Variation of MLM perplexity per branch compared to HyProt on test set by sequence length bin. Lower perplexity increase is better.}
  \label{fig:ppl_ablation}
\end{figure}

The two branches specialize by length. In long contexts, the Mamba branch carries the model, as removing it raises perplexity far more than removing attention. At short-to-mid lengths the roles reverse, removing attention increases perplexity dramatically ($\sim$$+42$, versus $\sim$$+16$ for Mamba), so attention is what carries the model there. The two cross over at $\sim$8k residues. The absolute magnitudes are large since removing a whole branch is a severe perturbation; the takeaway result here is the length-dependent crossover, not the magnitudes.

\end{document}